\documentclass[conference]{IEEEtran}
\IEEEoverridecommandlockouts
\usepackage{cite}
\usepackage{amsmath,amssymb,amsfonts}
\usepackage{algorithmic}
\usepackage{graphicx}
\usepackage{textcomp}
\usepackage{xcolor}
\usepackage{subcaption}
\usepackage{parskip}
\usepackage{hyperref}

\def\BibTeX{{\rm B\kern-.05em{\sc i\kern-.025em b}\kern-.08em
    T\kern-.1667em\lower.7ex\hbox{E}\kern-.125emX}}
\begin{document}

\title{Towards More Robust Representations for Low-Resource Clinical Diagnosis: Parkinson's Disease Detection as a Test Case}

\author{
\IEEEauthorblockN{Mhd Adnan Albani}
\IEEEauthorblockA{Independent Researcher}
\and
\IEEEauthorblockN{Riad Sonbol}
\IEEEauthorblockA{Higher Institute for Applied Science and Technology}
}

\maketitle

\begin{abstract}
Several clinical machine learning applications suffer from limited labeled data for various reasons, including privacy issues, costly expert labeling, and high inter-subject variability. These conditions limit the development of robust, generalizable diagnostic models, particularly for neurodegenerative disorders where large-scale datasets are rarely available. To address this challenge, we propose a self-supervised framework that learns a more robust representation under low-resource constraints. Our approach uses SimCLR to learn meaningful features from unlabelled data and incorporates adversarial training to ensure the representations focus on disease-related patterns rather than individual differences. To verify the effectiveness of our framework, we evaluated the retrieved representation for analysing Parkinson's disease (PD) handwriting. In this task, we classify hand-drawn images to identify PD cases. The results show that the proposed learning framework successfully extracted more robust features than state-of-the-art approaches, achieving 98.18\% accuracy on the NewHandPD dataset. This result was 2\% higher than the top-performing results, which suggests that the proposed framework can serve as a general solution for low-resource disease detection beyond Parkinson's disease.
\end{abstract}


\section{Introduction}

Deep learning has emerged as a dominant standard in the medical field, demonstrating strong performance across a wide range of clinical applications, such as medical imaging, diagnosis, and outcome prediction \cite{j,k}. However, these models usually require large volumes of annotated data to achieve reliable, generalizable results. In a healthcare setting, such data are rarely available due to privacy concerns, the cost of expert labeling, and high inter-subject variability \cite{l,m}. These challenges are consistently identified as a fundamental bottleneck for deploying robust deep learning systems in real-world clinical environments \cite{a}.

Transfer learning has been widely used to address similar data problems by fine-tuning models that have been pre-trained on large, general-purpose image datasets such as ImageNet. Nevertheless, recent studies indicate that transfer learning from general-purpose models faces challenges due to fundamental differences in data size, features, and task specifications between natural image classification and target medical tasks. \cite{o,n}. Raghu et al. \cite{o}. neither shallow tuning nor deep tuning
was the optimal choice for a particular application \cite{n}. Together, these findings indicate that the limited effectiveness of transfer learning is attributed to the substantial distribution mismatch between generic and medical images with respect to texture, structure, and semantic content \cite{a}.

These limitations have prompted a shift toward learning representations directly from unlabeled medical data \cite{p}. Self-supervised learning (SSL) has emerged as a strong substitute for supervised training by enabling models to learn informative representations without manual annotations, achieved through pretext tasks such as masking and contrastive learning \cite{c,aa}. The advantages of self-supervised learning under low-resource conditions have been validated in multiple healthcare-related domains \cite{d,i}. For example, Hilbert et al. \cite{d} pretrained neural networks on unlabeled radiological image data and showed that the learned representations improved outcome prediction after endovascular treatment in acute ischemic stroke patients, while removing the need for manual feature annotation. As a further standalone example, Krishna et al. \cite{e} demonstrated that large self-supervised speech models fine-tuned with only a small fraction of labeled data achieve superior performance compared to traditional supervised approaches in low-resource recognition settings. These cases illustrate that self-supervised pretraining can recover strong, task-relevant representations even when labeled data are scarce.

Despite recent advances, self-supervised learning remains heavily reliant on the underlying data distribution, constraining its generalization capacity in healthcare settings \cite{kl}. Prior research has primarily emphasized enhancing label efficiency, yet has often overlooked the significant inter-subject variability present in clinical data.

In this paper, we propose a self-supervised learning framework targeted towards obtaining robust representations in low-resource settings. The suggested framework adopts SimCLR to extract robust generalizable features from unlabeled data, integrating adversarial training to emphasize disease-relevant patterns while reducing individual-specific variations. We evaluated our framework on Parkinson's disease by classifying hand-drawn images to identify PD cases. The results demonstrate that the proposed approach is effective and holds promise as a solution for low-resource disease detection.

The remaining sections of this paper are structured as follows: Section~\ref{sec:related} reviews related works. Section~\ref{sec:method} describes the proposed methodology. Section~\ref{sec:downstream} describes the downstream task. Section~\ref{sec:experiment} presents the experimental study, setup, evaluation protocol, and the results. Finally, Section~\ref{sec:conclusion} concludes with key contributions, future directions, and threats to validity.

\section{Related Works}\label{sec:related}

The challenge of limited labeled data has motivated extensive research in data-efficient learning strategies for medical applications. Existing approaches span a wide range of methods, including traditional transfer learning, few-shot learning, self-supervised learning, and contrastive representation learning.

Alzubaidi et al. \cite{a} proposed in-domain pretraining on unlabeled skin and breast cancer images; their approach achieved an F1-score of 98.53\% for skin cancer classification and 97.51\% accuracy for breast cancer detection---improvements of nearly 10--12\% over training from scratch. Apart from classification, Feng et al. \cite{f} addressed the issue of extreme label scarcity in medical image segmentation using an Interactive Few-Shot Learning (IFSL) framework requiring only 10 annotated slices per task. With this approach, they achieved a mean Dice score of 55.85\% without interaction, improved to 64.4\% with minimal user corrections.

Self-supervised learning (SSL) has proven its effectiveness in using unlabeled data to improve learning under limited supervision. Chen et al. \cite{g} introduced a context restoration SSL framework, improving fetal ultrasound classification F1-score from 62.85\% to 69.93\% using only 25\% of labeled data, reducing errors by over 70\% in some cases, and achieving Dice scores surpassing 84\% for whole tumor segmentation. Similarly, Wang et al. demonstrated that contrastive SSL methods consistently achieve superior performance over random initialization as well as ImageNet pretraining, often resulting in 5--15\% gains in accuracy and Dice scores while needing as little as 10--20\% of labeled data to achieve performance comparable to fully supervised models.

In the specific context of drawing-based PD detection, several recent deep learning approaches have been proposed. Aldhyani et al. \cite{aldhyani2024} applied DenseNet201 and VGG16 to spiral and wave drawings, targeting home-based early screening of PD. Farhah \cite{farhah2024} compared transfer-learning backbones---VGG19, InceptionV3, ResNet50V2, and DenseNet169---for spiral-drawing classification, with InceptionV3 achieving 89\% accuracy. While these methods report strong results, they are typically trained and evaluated at the image level, leaving cross-subject generalization insufficiently examined.

In prior work \cite{albani2025crosspatient}, We proposed a chunking-based strategy to handle cross-patient generalization on the NewHandPD dataset. The results show that image-wise cross-validation substantially inflates accuracy due to subject overlap between training and testing sets. The approach was evaluated under strict subject-wise protocols, confirming that suppressing subject-specific cues is central to reliable generalization---the same principle our adversarial framework enforces at the representation level.

Guo et al. \cite{ll} analyzed scanner-induced domain shift across seven medical imaging datasets spanning MRI, CT, and X-ray, demonstrating that deep learning models consistently fail to generalize when evaluated on images from unseen scanner manufacturers. Their findings reveal that even subtle acquisition differences substantially disrupt learned representations, and that simple noise augmentation provides no robustness gains, highlighting scanner variability as a fundamental barrier to reliable cross-patient and cross-site generalization in medical imaging.

Ericsson et al. \cite{zz} presented a broad survey of self-supervised representation learning, finding that SSL can acquire transferable features throughout vision, speech, text, and graph domains without manual annotations, achieving downstream performance and data efficiency comparable to supervised pretraining when sufficient unlabeled data is available. Nevertheless, the authors identified generalization as a major limiting factor, as the learned invariances are highly dependent on pretext tasks and augmentations.

Self-supervised learning has improved label efficiency in medical imaging; however, its generalization capability remains limited \cite{zz}. Many methods are trained on relatively homogeneous data and remain sensitive to patient variability and acquisition-related domain shifts \cite{ll}. Thus, despite reducing annotation requirements, learning stable and disease-relevant representations that generalize across subjects and acquisition settings remains an open challenge.

\begin{figure*}[h]
\centerline{\includegraphics[width=\textwidth]{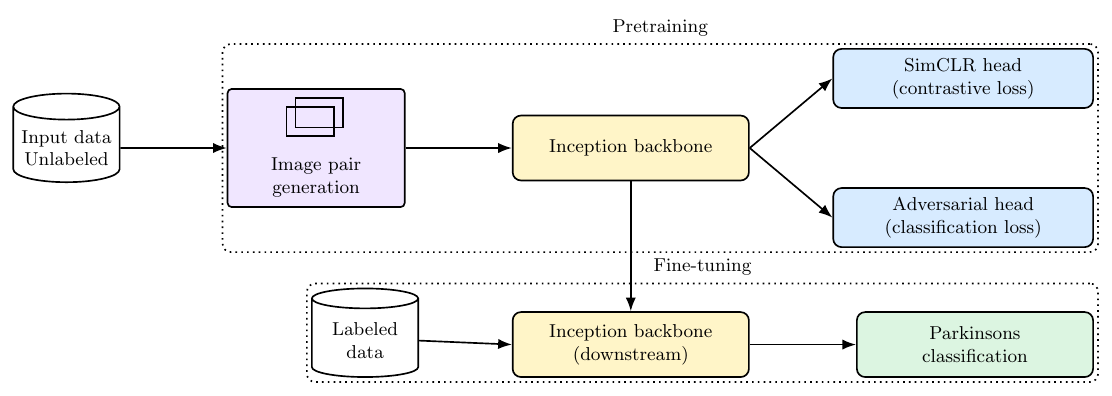}}
\caption{Pretraining with SimCLR and adversarial subject unlearning, followed by fine-tuning for Parkinson's classification.}
\label{fig:pipeline}
\end{figure*}

\begin{figure*}[h]
\centerline{\includegraphics[width=\textwidth]{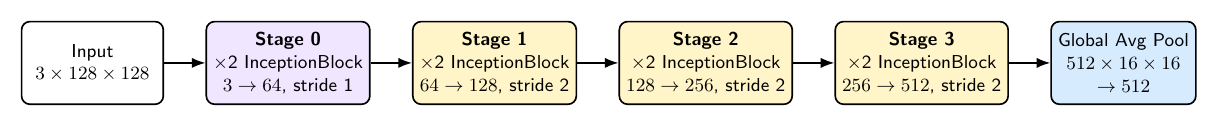}}
\caption{Architecture of the proposed backbone.}
\label{fig:backbone}
\end{figure*}

\section{Methodology}\label{sec:method}

We propose a hybrid methodology that incorporates self-supervised learning techniques with adversarial learning, designed to learn robust and subject-invariant feature representations from a small-scale dataset. Fig.~\ref{fig:pipeline} shows the complete pipeline. \textbf{The methodology starts by building a pretrained model} using a self-supervised approach based on an Inception-inspired backbone, with two heads: (1) a classical self-supervised head inspired by SimCLR, and (2) an adversarial learning head to constrain feature learning to be subject invariant. \textbf{The pretrained model is then fine-tuned on the targeted task} (PD detection).

\subsection{Pretraining Pipeline}\label{sec:pretraining}

To effectively leverage the dataset, the proposed pretraining pipeline integrates strong data augmentation, contrastive self-supervised representation learning, and adversarial subject-invariant feature regularization. This design enables robust feature learning from limited handwriting data while reducing subject-specific bias.

The pretraining pipeline is built on the NewHandPD Dataset, which consists of 66 individuals divided into 35 healthy subjects and 31 patients. Each subject performed 12 motor exams, including spiral drawings (4), meander drawings (4), circular movements (2), and left- and right-handed diadochokinesis. Handwriting dynamics were recorded using a smart pen, resulting in nine drawing images per subject along with signal recordings from all exams.

As shown in Fig.~\ref{fig:pipeline}, the pretraining pipeline consists of: (1) data preprocessing and image pair generation, (2) contrastive self-supervised pretraining, and (3) adversarial subject-invariant representation learning.
\begin{figure}[h]
    \centering
    \begin{subfigure}{0.13\linewidth}
        \includegraphics[width=\linewidth]{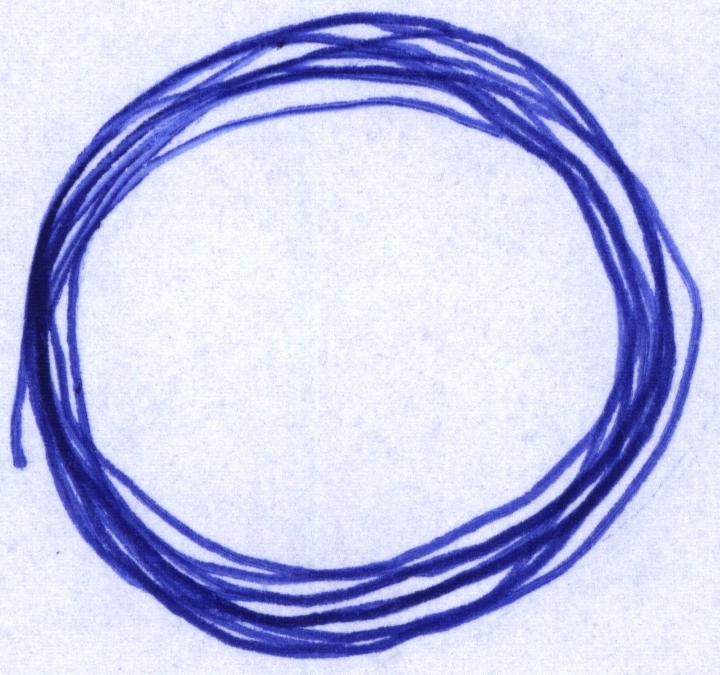}
        \caption*{a1}
    \end{subfigure}
    \begin{subfigure}{0.13\linewidth}
        \includegraphics[width=\linewidth]{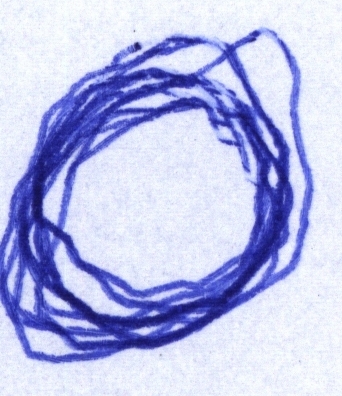}
        \caption*{a2}
    \end{subfigure}
    \hspace{0.4cm}
    \begin{subfigure}{0.13\linewidth}
        \includegraphics[width=\linewidth]{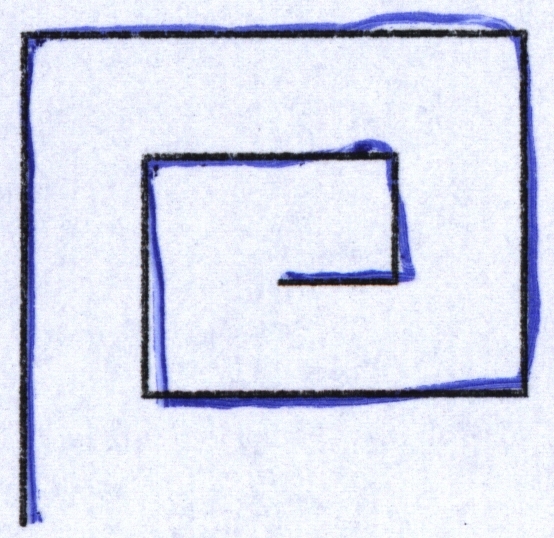}
        \caption*{b1}
    \end{subfigure}
    \begin{subfigure}{0.13\linewidth}
        \includegraphics[width=\linewidth]{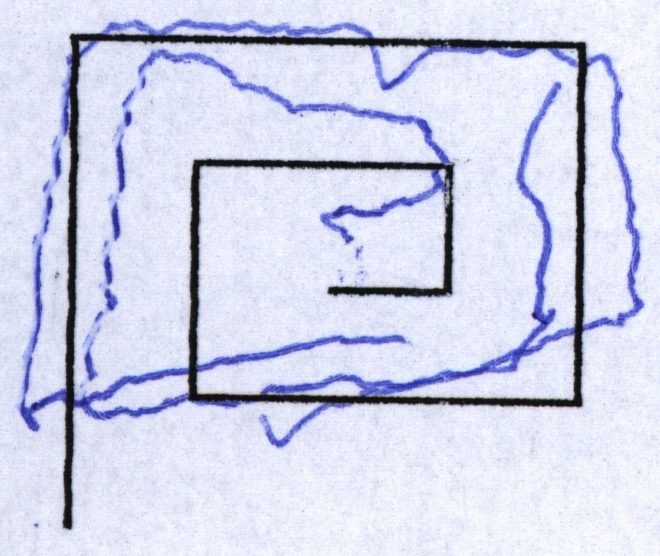}
        \caption*{b2}
    \end{subfigure}
    \hspace{0.4cm}
    \begin{subfigure}{0.13\linewidth}
        \includegraphics[width=\linewidth]{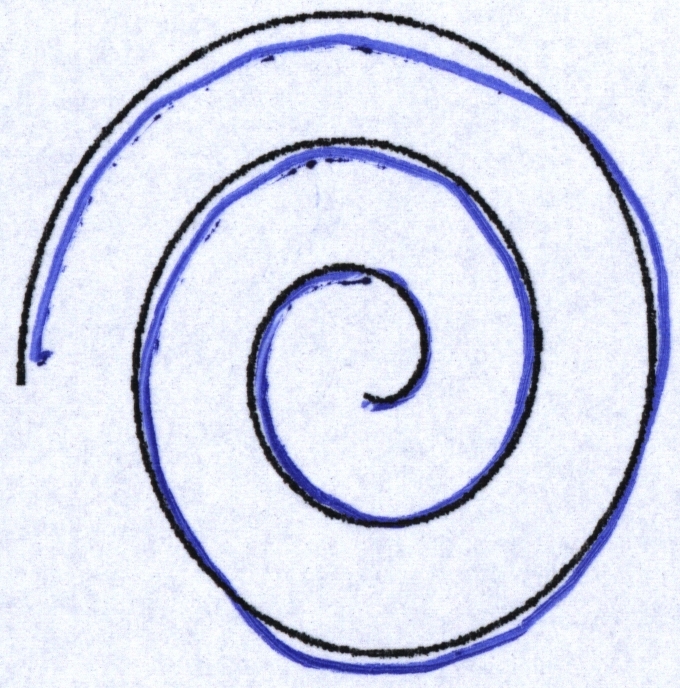}
        \caption*{c1}
    \end{subfigure}
    \begin{subfigure}{0.13\linewidth}
        \includegraphics[width=\linewidth]{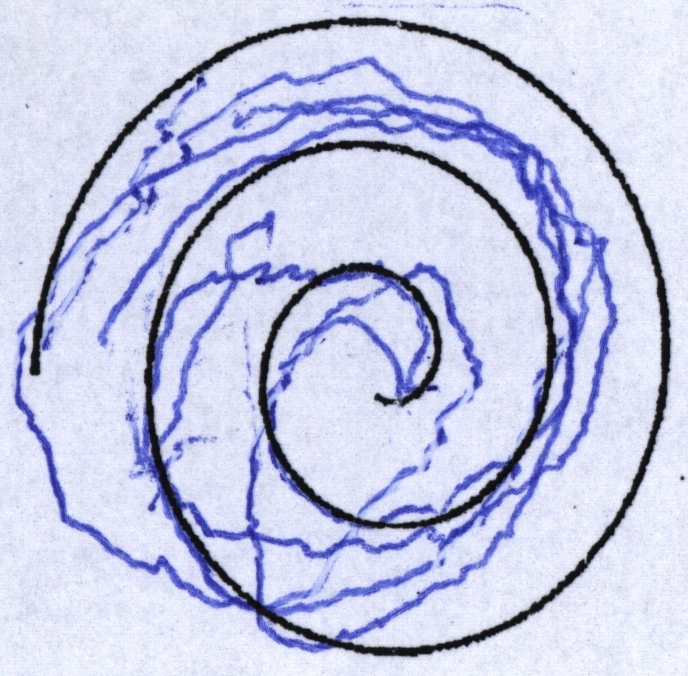}
        \caption*{c2}
    \end{subfigure}
    \caption{Sample handwriting drawings from the NewHandPD dataset across the three exam types---(a) circular, (b) meander, and (c) spiral---for a healthy subject (column 1) and a patient (column 2). The patient samples exhibit visibly more tremor, irregular spacing, and loss of smoothness, reflecting motor impairments characteristic of Parkinson's disease.}
    \label{fig:drawings_horizontal}
\end{figure}

The NewHandPD dataset \cite{tt} \footnote{The NewHandPD dataset is publicly available at \url{https://wwwp.fc.unesp.br/~papa/pub/datasets/Handpd/}.} is a publicly available benchmark for handwriting-based Parkinson's disease assessment.  It contains 66 individuals---35 healthy controls and 31 patients---each completing a set of standardized motor exams designed to elicit the fine-motor deficits associated with the disease. The exams span three drawing types: spiral, meander, and circular movements, yielding nine drawing images per subject. As illustrated in Fig.~\ref{fig:drawings_horizontal}, the visual differences between healthy and patient drawings---such as tremor-induced waviness and inconsistent line control---provide the discriminative cues that the model is expected to capture, while the limited subject count makes the setting representative of the low-resource conditions targeted in this work.

\subsubsection{Data Preprocessing and Image Pair Generation}

For self-supervised pretraining, each input image is first resized to $256 \times 256$ pixels and subsequently transformed through a series of stochastic augmentations to generate multiple views for contrastive learning. A \textit{RandomResizedCrop} operation produces $128 \times 128$ pixel crops, with a scale range of $(0.08, 0.20)$ and an aspect ratio between $0.6$ and $1.6$. Horizontal flipping is performed with a probability of $0.5$ to introduce geometric invariance.

To enhance contrastive diversity, a multi-crop strategy is employed in which nine independently augmented views are generated from each image. These multiple crops are treated as positive pairs within the contrastive loss formulation, encouraging the encoder to learn invariant representations under strong spatial transformations.

\subsubsection{Contrastive Self-Supervised Pretraining}

The self-supervised component follows a SimCLR-style contrastive learning framework utilizing a custom Inception-inspired convolutional encoder. The backbone (Fig.~\ref{fig:backbone}) consists of four hierarchical stages constructed from Inception blocks with progressive downsampling, producing feature maps with channel dimensions of $64$, $128$, $256$, and $512$, respectively. Global adaptive average pooling yields a fixed $512$-dimensional embedding for each input view.

A projection head maps encoder outputs into a contrastive latent space using a two-layer MLP with dimensions $512 \rightarrow 256 \rightarrow 64$, followed by $\ell_2$ normalization. The network is trained using a multi-positive InfoNCE objective, where all augmented views originating from the same image form positive pairs, while views from different images act as negatives.

\subsubsection{Adversarial Subject-Invariant Representation Learning}

In resource-limited clinical settings, where each subject contributes multiple samples, the contrastive objective can unintentionally promote clustering of representations by individual identity rather than disease-related characteristics. While contrastive SSL effectively exploits unlabeled data by enforcing invariance over augmented views of the same image, it does not explicitly prevent the model from encoding subject-specific handwriting traits. To mitigate this, we incorporate an adversarial training mechanism that explicitly suppresses subject-discriminative information through a gradient reversal strategy. By training a subject classifier to predict individual identity while simultaneously encouraging the encoder to maximize subject classification error, the learned representations are driven to discard personal handwriting styles and focus on disease-relevant patterns.

Each input image is associated with a subject identity label. A subject classification head is attached to the encoder through a Gradient Reversal Layer (GRL), consisting of a two-layer fully connected network with dimensions $512 \rightarrow 256 \rightarrow N$, where $N$ denotes the number of subjects.

\subsubsection{Overall Pretraining Objective}

The complete self-supervised pretraining objective combines contrastive representation learning with adversarial subject regularization:
\begin{equation}
\mathcal{L} = \mathcal{L}_{\text{NCE}} + \alpha \, \mathcal{L}_{\text{SID}}
\end{equation}

\section{Downstream Fine-Tuning}\label{sec:downstream}

After self-supervised pretraining, we transfer the learned encoder to the Parkinson's detection task (Healthy vs. Patient) by attaching a lightweight classification head. Concretely, we reuse the pretrained convolutional encoder and add a linear layer that maps the encoder's pooled latent representation to two logits (Healthy/Patient). During downstream training, we optimize cross-entropy on labeled images using full-image inputs (resize + pad to square, then normalize), without additional heavy augmentations, so that performance reflects how separable the pretrained representations are for the clinical classification objective.

\begin{figure*}[htbp]
\centering
\begin{subfigure}[t]{0.32\textwidth}
\centering
\includegraphics[width=\linewidth]{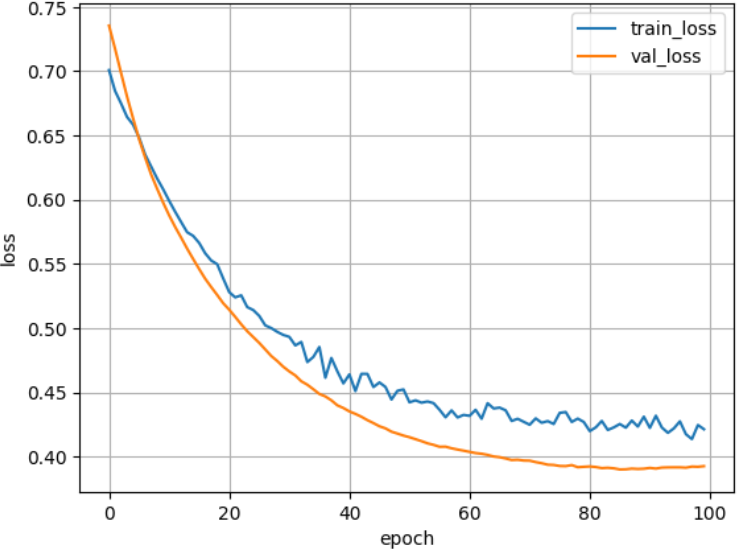}
\caption{Head Only}
\end{subfigure}
\hfill
\begin{subfigure}[t]{0.32\textwidth}
\centering
\includegraphics[width=\linewidth]{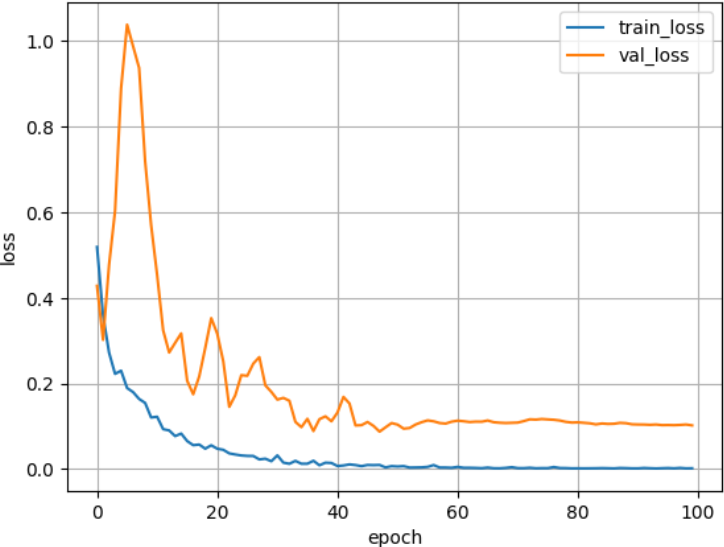}
\caption{Full FT (no warmup)}
\end{subfigure}
\hfill
\begin{subfigure}[t]{0.32\textwidth}
\centering
\includegraphics[width=\linewidth]{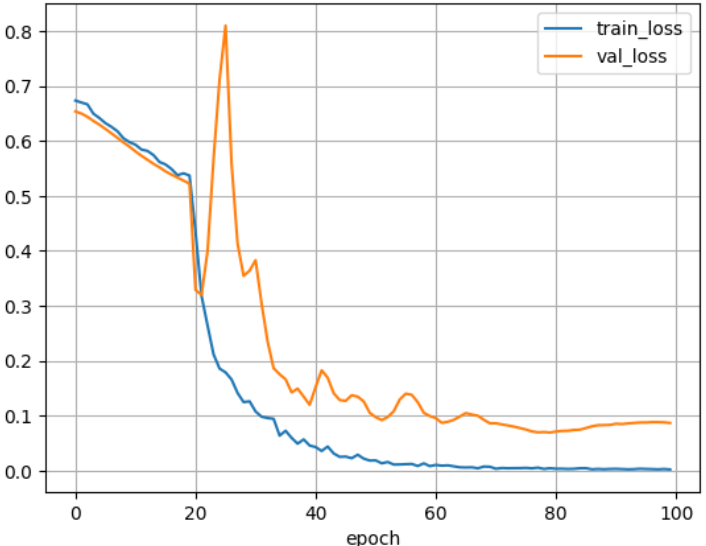}
\caption{Full FT (warmup)}
\end{subfigure}
\caption{Training loss curves for each fine-tuning method.}
\label{fig:three-images}
\end{figure*}
\section{Experiments}\label{sec:experiment}

This section presents the experimental evaluation of the proposed framework. We first describe the dataset and evaluation protocol, then detail the fine-tuning strategies used to probe the learned representations, and finally report and discuss the results. The experiments are designed to answer two questions: (1) how separable and useful are the adversarial self-supervised representations for Parkinson's classification, and (2) what is the specific contribution of the adversarial subject-invariance component relative to a purely contrastive baseline.

\subsection{Implementation Details}
All experiments were implemented in PyTorch and conducted on Google Colab
Pro+ using a single NVIDIA A100 (80~GB) GPU.A fixed random seed was set for Python,
NumPy, and PyTorch (including CUDA) to ensure reproducibility of the data
splits, augmentations, and weight initialization.

\subsection{Dataset and Evaluation Protocol}

The NewHandPD dataset \cite{tt} comprises 66 individuals (35 healthy
subjects and 31 patients), each performing standardized motor exams
recorded as hand-drawn images, yielding nine drawing images per subject.
A 20\%/80\% train/validation split is adopted, preserving both
class balance and drawing-type distribution across sets.

Because each subject contributes multiple drawings, an image-level split
can distribute samples from the same individual across both partitions.
Rather than relying solely on a subject-disjoint split to prevent this,
our framework addresses subject leakage at the representation level: the
adversarial gradient-reversal objective explicitly suppresses
subject-discriminative information during pretraining, so that the features
used for classification encode disease-relevant patterns rather than
individual handwriting identity (Section~\ref{sec:pretraining}). This
design directly targets the mechanism by which subject leakage would
otherwise inflate the results.

Performance is evaluated using classification accuracy, precision, recall,
and F1-score.

\subsection{Fine-Tuning Strategies}

Three training strategies were conducted to gain more insights into the effectiveness of the adversarial self-supervised stage.

\begin{enumerate}
    \item \textbf{Head only strategy}: The backbone parameters are frozen and only the classification head is trained, to evaluate the effectiveness of the adversarial self-supervised representation directly.
    \item \textbf{Full fine-tuning strategy}: Both the backbone and head are updated during supervised training. Two scenarios are evaluated: (1) \textbf{without warm-up}, where the full network is trained from the first epoch; and (2) \textbf{with warm-up}, where the backbone is frozen for the first $10$ epochs and subsequently unfrozen for the remainder of training.
\end{enumerate}

\subsection{Results}

Table~\ref{tab:downstream_acc} shows the results of the tested strategies. Using the head-only strategy, the model achieved close to 87\% accuracy, confirming that the adversarial self-supervised representations are useful for classifying PD patients. Under the full fine-tuning strategy, accuracy reached 95\%. The introduction of a warm-up phase further increased performance to 98\%, primarily by mitigating co-adaptation effects when all parameters are optimized from the initial epoch. By freezing the backbone during the first ten epochs, early training is stabilized, guiding the model toward a more favorable loss landscape. This effect is illustrated in Fig.~\ref{fig:three-images}.

The proposed framework achieved an accuracy of \textbf{98\%}, exceeding the reported state-of-the-art (SOTA \cite{Kansizoglou}) performance of 96\% by 2 percentage points. A direct comparison between models trained with and without adversarial learning further highlights this contribution: across all fine-tuning strategies, adversarial training consistently yields higher validation accuracy and F1-scores. The most notable improvement is under the full fine-tuning with warm-up setting, where accuracy increases from 97\% to 98.32\%.

\begin{table}[htbp]
\caption{Downstream Performance Under Different Fine-Tuning Strategies With and Without Adversarial Training}
\label{tab:downstream_acc}
\begin{center}
\begin{tabular}{|l|c|c|c|c|c|}
\hline
\multicolumn{6}{|c|}{\textbf{With Adversarial}} \\
\hline
\textbf{Fine-tuning} & \textbf{Tr. Acc} & \textbf{Val Acc} & \textbf{Prec} & \textbf{Rec} & \textbf{F1} \\
\hline
SOTA \cite{Kansizoglou}        & --    & 0.96  & 0.99  & 0.95  & 0.96 \\
Head-only   & 0.833 & 0.87  & 0.87  & 0.87  & 0.87 \\
Full FT (no warmup) & 1.00 & 0.95 & 0.95 & 0.95 & 0.95 \\
Full FT (warmup)    & \textbf{1.00} & \textbf{0.98} & \textbf{0.98} & \textbf{0.98} & \textbf{0.98} \\
\hline
\multicolumn{6}{|c|}{\textbf{Without Adversarial}} \\
\hline
\textbf{Fine-tuning} & \textbf{Tr. Acc} & \textbf{Val Acc} & \textbf{Prec} & \textbf{Rec} & \textbf{F1} \\
\hline
Head-only   & 0.84  & 0.87  & 0.89  & 0.87  & 0.86 \\
Full FT (no warmup) & 1.00 & 0.94 & 0.94 & 0.94 & 0.94 \\
Full FT (warmup)    & 1.00 & 0.97 & 0.97 & 0.97 & 0.97 \\
\hline
\end{tabular}
\end{center}
\end{table}

\subsection{Discussion}

The experimental results support the central hypothesis of this work: enforcing subject invariance during self-supervised pretraining produces representations that generalize better across patients. The head-only results show that the frozen pretrained features are already linearly separable enough to reach 87\% accuracy without updating the backbone, indicating that disease-relevant structure is captured during pretraining rather than only during supervised fine-tuning. The consistent margin between the adversarial and non-adversarial variants across every fine-tuning strategy isolates the contribution of the gradient-reversal subject classifier, confirming that suppressing subject-discriminative information steers the encoder toward disease-relevant patterns instead of individual handwriting traits.

The benefit of the warm-up schedule indicates that representation quality alone is not sufficient; optimization dynamics also matter. Freezing the backbone for the first ten epochs prevents the randomly initialized head from corrupting the pretrained features through large early gradients, allowing the network to settle into a more favorable region of the loss landscape before joint optimization. This stabilizing effect, combined with adversarial subject invariance, yields the best overall result and explains why the warm-up variant produces the largest gain from the adversarial component. Overall, the findings suggest that the framework is not specific to handwriting or Parkinson's disease and could transfer to other low-resource clinical settings where multiple correlated samples per subject risk biasing the learned representation.

\section{Conclusion}\label{sec:conclusion}

In this paper, we proposed an adversarial self-supervised framework to
address low-resource learning scenarios. The framework consists of two
stages: first, an Inception-based backbone is trained using self-supervised
and adversarial objectives; second, the pretrained model is fine-tuned on
the target downstream task. Evaluated on Parkinson's disease detection, the
proposed approach reached an accuracy of 98\%, exceeding existing
state-of-the-art methods. Future research will focus on broader multi-dataset validation, extending the framework to other low-resource medical applications, and investigating alternative backbone architectures to further improve performance and transferability.

\end{document}